# A Leakage-Aware Benchmark for Native-Script Urdu SMS Spam Detection: Corpus, Evaluation Protocol and From-Scratch Neural Baselines

*Arooj Hanif*

*Department of Computer Science, The Islamia University of Bahawalpur, Bahawalnagar Campus, Pakistan 62300*
*aroojch807@gmail.com*

## Abstract

Short Message Service (SMS) spam is a persistent vector for financial fraud, yet automated filtering for Urdu, a morphologically rich, low-resource language written in a modified Perso-Arabic script, has been studied almost entirely in Roman Urdu. This paper opens the native-script setting with three contributions. First, we present a labelled corpus of Urdu-script SMS messages (2,273 collected messages, 1,571 exact-unique) together with a documented preparation pipeline. Second, we introduce a leakage-aware evaluation protocol that splits before augmenting, builds the vocabulary from training data only, verifies zero exact overlap between training and held-out data at both the raw-text and the cleaned-text level, and additionally audits near-duplicate redundancy with character n-gram similarity and clustering (588 clusters). Third, we establish strong from-scratch neural baselines that use no pretrained embeddings or language models: an embedding-plus-average-pooling network and a bidirectional LSTM (BiLSTM). On a held-out test set of 193 unaugmented messages, the baseline reaches 96.4% accuracy (macro F1 0.951) and the BiLSTM 95.9% (macro F1 0.945); both detect 44 of 47 spam messages (spam recall 0.936) while misclassifying only 4 to 5 of 146 legitimate messages. The two compact models perform comparably, which suggests that lexical cues carry most of the spam signal in short Urdu messages. Because the corpus is a convenience collection from a limited circle of contributors, the results characterise this benchmark and provide a reproducible reference point for future work on larger and more diverse Urdu-script data.

## 1. Introduction

The spread of mobile telephony across South Asia has been accompanied by a rise in unsolicited and often fraudulent SMS traffic, from harmless promotions to lottery, prize and banking scams that exploit trust. Automated spam filtering for English has matured thanks to well-established benchmarks such as the SMS Spam Collection [1]. Urdu, the national language of Pakistan and one of the most widely spoken languages in South Asia, has far fewer resources of this kind.

Prior work on Urdu-related SMS spam has concentrated on Roman Urdu, that is, Urdu transliterated into Latin letters [2, 8]. This is a sensible starting point, since Roman Urdu is common in informal messaging and easy to process with English-oriented tools. It leaves open the complementary and equally important case of spam composed and delivered directly in Urdu script (اردو رسم الخط), which brings its own orthographic and morphological characteristics: context-dependent letter shapes, optional diacritics and non-standardised informal spelling. This paper takes up that case.

**Contributions.** To the best of our knowledge, this is among the first studies to provide a labelled benchmark and from-scratch baselines for SMS spam detection in native Urdu script. Our contributions are:

- **A native-script Urdu SMS corpus** with a fully documented preparation pipeline (2,273 collected messages, 1,571 exact-unique, 1,179 unique after normalisation), Table 2.
- **A leakage-aware evaluation protocol** that splits before augmenting, derives the vocabulary from training data only, and checks train/validation/test independence at two levels (raw text and cleaned text), Figure 1.
- **A near-duplicate audit** based on character n-gram TF-IDF similarity and clustering, which goes beyond exact matching and yields cluster-grouped splits for stricter future evaluation.
- **Strong, reproducible from-scratch baselines**, an embedding-plus-average-pooling network and a BiLSTM, reaching 95.9–96.4% accuracy and macro F1 above 0.94 without any pretrained resource (Table 6, Figure 2).
- **An empirical insight** that two compact models with very different inductive biases perform comparably on short Urdu SMS text, pointing to the dominant role of lexical cues.

## 2. Related Work

### 2.1 SMS and text spam detection

The SMS Spam Collection established a widely used English benchmark on which classical classifiers such as Naive Bayes and Support Vector Machines were evaluated [1]. Later work applied deep learning; for example, Roy, Singh and Banerjee reported that convolutional and LSTM models improve over traditional machine-learning baselines for SMS spam filtering [10]. These studies, however, concentrate on English text.

### 2.2 Roman Urdu and Urdu-script spam and text classification

Mehmood et al. conducted an early study of bilingual (Roman Urdu/English) SMS spam filtering on a manually annotated corpus of 8,449 messages and reported 92.2% accuracy with traditional classifiers [8]. Ayaz et al. studied fraud and spam SMS in Roman Urdu on a dataset of 1,050 messages (484 fraud, 566 normal), where an SVM performed best [2]. In the email domain, Siddique et al. addressed Urdu-script spam by machine-translating an English corpus, because no native Urdu-script spam corpus was available [11]. Beyond spam, transformer-based models have been applied to other Urdu text-classification tasks such as Roman Urdu hate-speech detection [3]. Table 1 positions our work relative to these studies.

**Table 1.** Positioning of this work relative to prior spam-detection studies involving Urdu or SMS data.

| Study | Text type | Language / script | Data | Distinguishing feature |
| --- | --- | --- | --- | --- |
| Almeida et al. [1] | SMS | English | SMS Spam Collection | Standard English benchmark |
| Mehmood et al. [8] | SMS | Roman Urdu + English | 8,449 messages | Early bilingual Roman Urdu study |
| Ayaz et al. [2] | SMS | Roman Urdu | 1,050 messages | Fraud/spam detection in the Pakistani context |
| Siddique et al. [11] | Email | Urdu script (machine-translated) | Translated English corpus | Urdu-script spam via translation |
| This work | SMS | Native Urdu script | 1,571 unique (4,577 in final splits) | Native-script corpus, leakage-aware protocol, near-duplicate audit, from-scratch baselines |

Table 1 shows that the combination of native Urdu script, SMS text and an explicit leakage-aware protocol is not covered by the studies we are aware of, which is the space this paper addresses.

### 2.3 Data augmentation for low-resource text classification

Wei and Zou introduced Easy Data Augmentation (EDA), four simple token-level operations (synonym replacement, random insertion, random swap and random deletion) that improve text classification, particularly on small datasets [12]. Karimi, Rossi and Prati proposed AEDA, which inserts punctuation marks while keeping all original tokens [7]. We adapt the spirit of EDA to Urdu-script SMS, drawing substitution words exclusively from the corpus itself because Urdu synonym resources are less mature than their English counterparts.

### 2.4 Data leakage and evaluation integrity

Data leakage, the inadvertent influence of test-set information on training, is a widespread and often subtle cause of over-optimistic results in machine-learning-based science [6]. In augmented text corpora it arises when near-duplicate variants of one source message fall on both sides of a split. We treat this risk as a design requirement and build the evaluation protocol around it (Section 3.3).

## 3. Corpus and Data Preparation

### 3.1 Collection and annotation

The corpus was assembled by the author from SMS messages collected from different friends and colleagues, together with messages received on her own mobile phone. Spam-class messages are unsolicited scam or promotional messages, with themes such as lottery and prize announcements, cash- or cheque-collection claims and customer-notification-style offers. Ham-class messages are everyday legitimate personal messages. Each message was then labelled manually by the author as spam (1) or ham (0), following a written guideline: spam is unsolicited scam, fraud or advertising content, and ham is personal conversational content To the best of our knowledge, no publicly released, labelled native Urdu-script SMS spam corpus was available when this work was carried out, a gap also noted in Urdu-script spam research [11].

### 3.2 Corpus construction and normalisation

The raw file contained 2,273 labelled messages. Removing 702 exact duplicates left 1,571 unique messages (809 spam, 762 ham), a close to balanced seed corpus. Because the preprocessing step (Section 4.1) removes digits and punctuation, messages that differ only in a phone number, an OTP or an amount become identical after normalisation; removing these leaves 1,179 unique messages (418 spam, 761 ham). Spam therefore shows strong template structure, as is typical of spam campaigns, whereas ham messages are almost all distinct. Near-duplicate clustering (Section 3.4) groups the corpus into 588 clusters. Table 2 summarises these stages.

**Table 2.** Corpus construction: from raw collection to normalised, near-duplicate-clustered corpus.

| Stage | Messages | Spam | Ham | Note |
| --- | --- | --- | --- | --- |
| Raw collection | 2,273 | – | – | Collected messages, including repeats |
| After exact de-duplication | 1,571 | 809 | 762 | 702 exact duplicates removed; seed corpus for splitting |
| After normalisation and de-duplication | 1,179 | 418 | 761 | Digits, Latin characters and punctuation removed |
| Near-duplicate clusters | 588 clusters | – | – | Character 2–4-gram TF-IDF cosine similarity + connected components |

### 3.3 Leakage-aware splitting and augmentation

Neural models benefit from more training data, so the training pool was expanded with token-level augmentation inspired by EDA [12]. The order of operations matters. An early pipeline that augmented first and split afterwards produced very high scores (about 99% accuracy). Because augmented variants of a message are by construction highly similar to one another, near-duplicates of the same source message could land in different splits, so the model could indirectly see evaluation content during training [6]. We turned this observation into the design of the final protocol, which splits first and augments second (Figure 1):

- The 1,571 exact-unique messages were first split into a training pool and held-out validation (200) and test (300) pools of original messages that are never augmented.
- Only the training pool was augmented, using a label-conditional vocabulary built from the training pool alone. Every generated candidate was compared with all previously accepted messages and discarded if it duplicated one.
- A second, independent check was run after the cleaning function was applied, which catches overlaps that are invisible at the raw-text level (for example, messages differing only in a number). Held-out messages whose cleaned text coincided with a training message were removed from the held-out partitions, leaving 140 validation and 193 test messages. Of the 300 initial test messages, 107 were removed, 72 of them spam; this explains why spam is 24% of the final test set (47 of 193), and it makes the test set stricter, because the spam messages that remain are those without an exact template counterpart in training.
- The vocabulary and class weights were computed from the training split only, and a final automated assertion confirmed zero cleaned-text overlap among the three partitions before any model was trained.

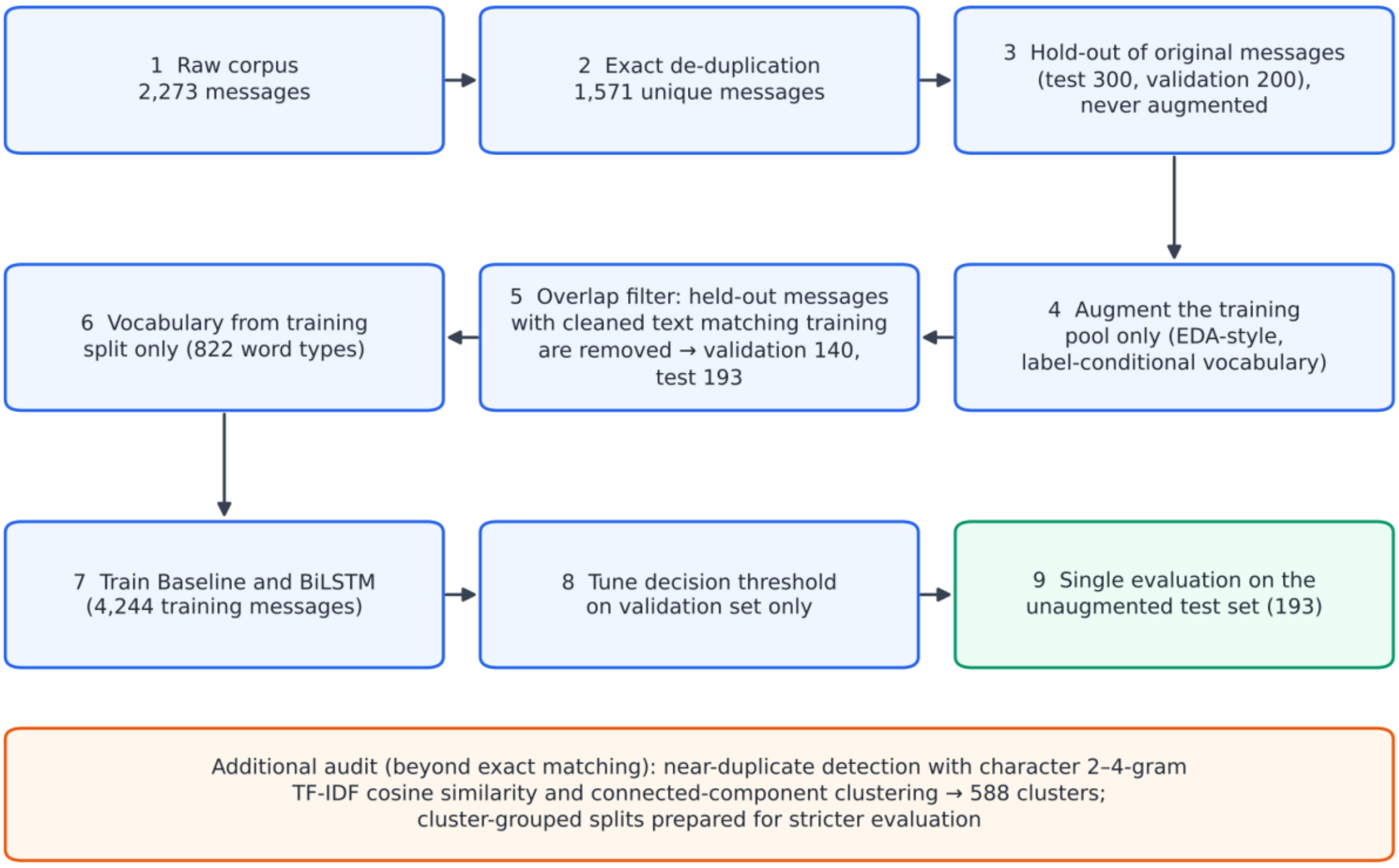

**Figure 1.** Leakage-aware pipeline.

The nine steps run left to right and top to bottom. The key design decision is at step 3, where held-out data are separated from the training pool before augmentation (step 4), so that augmented variants can never reach the validation or test sets. Step 5 adds the cleaned-text overlap filter, which removes held-out messages with a training counterpart. Steps 6 to 9 show that every learned or tuned quantity (vocabulary, weights, threshold) is fixed before the test set is used, and that the test set is evaluated once. Table 3 gives the resulting split sizes.

**Table 3.** Dataset composition of the final training, validation and test splits.

| Split | Composition | Messages | Ham (0) | Spam (1) |
| --- | --- | --- | --- | --- |
| Training | Originals + augmented | 4,244 | 2,153 | 2,091 |
| Validation | Original, unaugmented | 140 | 72 | 68 |
| Test | Original, unaugmented | 193 | 146 | 47 |
| Total | | 4,577 | 2,371 | 2,206 |

### 3.4 Near-duplicate audit

Exact and normalised matching cannot detect messages that share a template but differ in a few words. We therefore measured redundancy with character 2–4-gram TF-IDF cosine similarity and grouped messages into connected components, which gave the 588 clusters in Table 2. Under the original random split, about 54% of the 193 test messages had at least one training message with cosine similarity of 0.8 or higher. This is an informative property of templated spam and a clear argument for cluster-aware evaluation: it shows that exact-match checks, although necessary, do not by themselves guarantee independence between splits. We have prepared cluster-grouped splits, in which all members of a cluster stay on the same side, and we will release them with the corpus so that future work can evaluate under this stricter protocol. The results in Section 5 are accordingly reported for the exact-overlap-controlled protocol, and Section 7 outlines how they will be extended to grouped splits.

## 4. Methodology

### 4.1 Implementation and preprocessing

All experiments were run in Google Colaboratory using Python, pandas and NumPy for data handling, PyTorch for the models, scikit-learn for class weights and metrics, and Matplotlib and Seaborn for plots. A fixed seed (42) was applied to Python, NumPy and PyTorch. Each message was reduced to characters in the Urdu Unicode block (U+0600–U+06FF) and whitespace; digits, Latin characters and punctuation were removed, whitespace was collapsed, and messages that became empty were discarded. Tokenisation was whitespace splitting, since Urdu lacks a widely adopted, freely available tokeniser comparable to those for English.

### 4.2 Augmentation operations

For each new training message, one of the five operations in Table 4 was chosen at random. Substituted and inserted words came only from the label-conditional vocabulary of the training pool (spam augmentations from spam words, ham augmentations from ham words), so no external vocabulary entered the pipeline.

**Table 4.** Token-level augmentation operations applied to the training pool only.

| Operation | Description |
| --- | --- |
| Random deletion | Each word removed independently with probability $p = 0.15$; skipped for messages of four words or fewer. |
| Random swap | Two randomly chosen word positions exchanged, repeated once or twice per message. |
| Random insertion | One or two words from the label-conditional training vocabulary inserted at random positions. |
| Random replacement | One or two words replaced with words from the label-conditional training vocabulary. |
| Combination | One random swap followed by one random insertion on the same message. |

## 4.3 Vocabulary and sequence encoding

The vocabulary was built from the final training split only, keeping word types that occur at least twice and reserving symbols for padding and unknown words. This gave 822 word types. Messages were encoded as sequences of 25 token indices (zero-padded or truncated), a length that comfortably exceeds the average message length of about 12 words.

## 4.4 Model architectures

Two classifiers were implemented from scratch in PyTorch with randomly initialised embeddings learned only from the training corpus; no pretrained embeddings (e.g. Word2Vec [9] or fastText) or language models were used, so the reported performance reflects the architectures and the corpus alone.

**Baseline (embedding + average pooling).** Embeddings of dimension 48 are mean-pooled over non-padding positions into one message vector, followed by dropout (0.5), a 24-unit ReLU layer, dropout (0.3) and a two-class output layer. The model is order-invariant: it records which words are present but not their order.

**BiLSTM.** The same embeddings feed a single-layer bidirectional LSTM [5] with 48 hidden units per direction. The final forward and backward states are concatenated into a 96-dimensional vector and passed through the identical classification head, so the two models differ only in how they summarise the sequence. A larger first configuration (dimension 96) overfitted from the first epoch; reducing its capacity and strengthening regularisation produced the stable configuration reported here.

## 4.5 Class imbalance, training and threshold tuning

Both models used class-weighted cross-entropy with inverse-frequency weights computed on the training split [4]; the spam weight was further multiplied by 1.3 to favour spam recall, because a missed spam message was judged more costly than a false alarm. Optimisation used Adam with a reduce-on-plateau learning-rate schedule and early stopping on validation loss (patience 8, maximum 40 epochs), which restores the best checkpoint. The decision threshold was chosen on the validation set by scanning 0.30 to 0.70 in steps of 0.02 to maximise spam F1, and then applied unchanged to the test set. Table 5 lists the complete configuration.

**Table 5.** Final training hyperparameters shared by both models (unless noted).

| Hyperparameter | Value |
| --- | --- |
| Embedding dimension | 48 |
| LSTM hidden dimension (BiLSTM only) | 48 per direction (96 concatenated) |
| Fully connected hidden layer | 24 units, ReLU |
| Dropout (post-pooling or recurrent / post-hidden) | 0.5 / 0.3 |
| Maximum sequence length | 25 tokens |
| Vocabulary minimum frequency | 2 (training split only); 822 word types |
| Batch size | 32 |
| Optimiser; initial learning rate; weight decay | Adam; $3 \times 10^{-4}$; $1 \times 10^{-3}$ |
| Learning-rate scheduler | ReduceLROnPlateau (factor 0.5, patience 3, on validation loss) |
| Early stopping | Patience 8 epochs (validation loss); maximum 40 epochs |
| Class weighting | Inverse-frequency; spam weight × 1.3 |
| Decision threshold | Tuned on validation set, 0.30–0.70 (step 0.02), maximising spam F1 |
| Random seed | 42 |

### 4.6 Controlled comparison and evaluation protocol

The two architectures were trained and evaluated under identical conditions: the same splits, vocabulary, class weighting, threshold-tuning procedure, optimiser, scheduler and early-stopping rule. The architecture is therefore the only varying factor. All results use the 193-message test set, none of whose messages (original or augmented) appeared in training, vocabulary construction, class-weight computation or threshold tuning. We report per-class precision, recall and F1, accuracy, macro F1 and the confusion matrix.

## 5. Results

### 5.1 Overall performance

Table 6 and Figure 2 report test-set performance. Both models perform strongly. The baseline reaches 96.4% accuracy and a macro F1 of 0.951, and the BiLSTM reaches 95.9% accuracy and a macro F1 of 0.945. Ham precision is 0.979 for both models, and both identify 93.6% of spam messages (44 of 47). These scores are obtained with models of only 48-dimensional embeddings and a 822-word vocabulary, trained from scratch.

**Table 6.** Test-set performance of the two from-scratch models on the 193-message held-out test set (higher is better).

| Metric | Baseline (embedding + average pooling) | BiLSTM |
| --- | --- | --- |
| Accuracy | 0.964 | 0.959 |
| Ham precision | 0.979 | 0.979 |
| Ham recall | 0.973 | 0.966 |
| Ham F1-score | 0.976 | 0.972 |
| Spam precision | 0.917 | 0.898 |
| Spam recall | 0.936 | 0.936 |
| Spam F1-score | 0.926 | 0.917 |
| Macro F1-score | 0.951 | 0.945 |

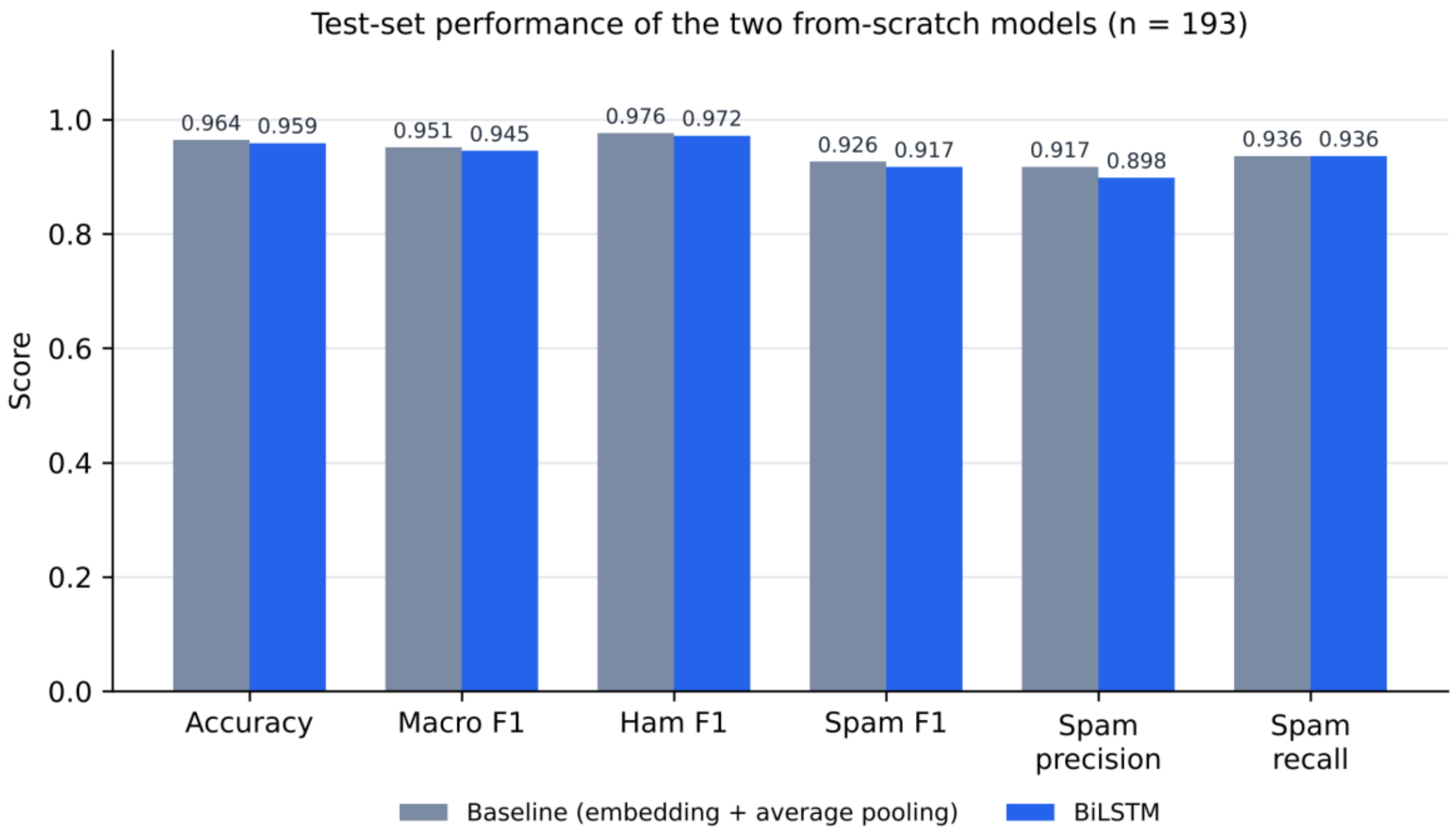

**Figure 2.** Comparison of the two models on six test-set metrics.

Each group of bars is one metric, with the baseline in grey and the BiLSTM in blue; the value is printed above each bar. All twelve bars lie between 0.898 and 0.976, so both models are strong on both classes, not only on the larger ham class. The bars within each pair are almost the same height; the largest gap is in spam precision (0.917 versus 0.898). Because the test set has 193 messages, the accuracy difference between the models (0.964 versus 0.959) corresponds to exactly one message (186 versus 185 correct), so we regard the two models as comparable rather than ranking them.

## 5.2 Error analysis

Table 7 and Figure 3 show where the remaining errors occur. Of 193 test messages, the baseline classifies 186 correctly and the BiLSTM 185. Both models miss the same number of spam messages (3 of 47) and raise only 4 (baseline) and 5 (BiLSTM) false alarms among 146 legitimate messages, a false-positive rate of 2.7% and 3.4%.

**Table 7.** Confusion matrices of both models on the test set (n = 193; rows are actual classes, columns are predicted classes).

| Model | Actual class | Predicted ham | Predicted spam |
|---|---|---|---|
| Baseline | Ham | 142 | 4 |
| Baseline | Spam | 3 | 44 |
| BiLSTM | Ham | 141 | 5 |
| BiLSTM | Spam | 3 | 44 |

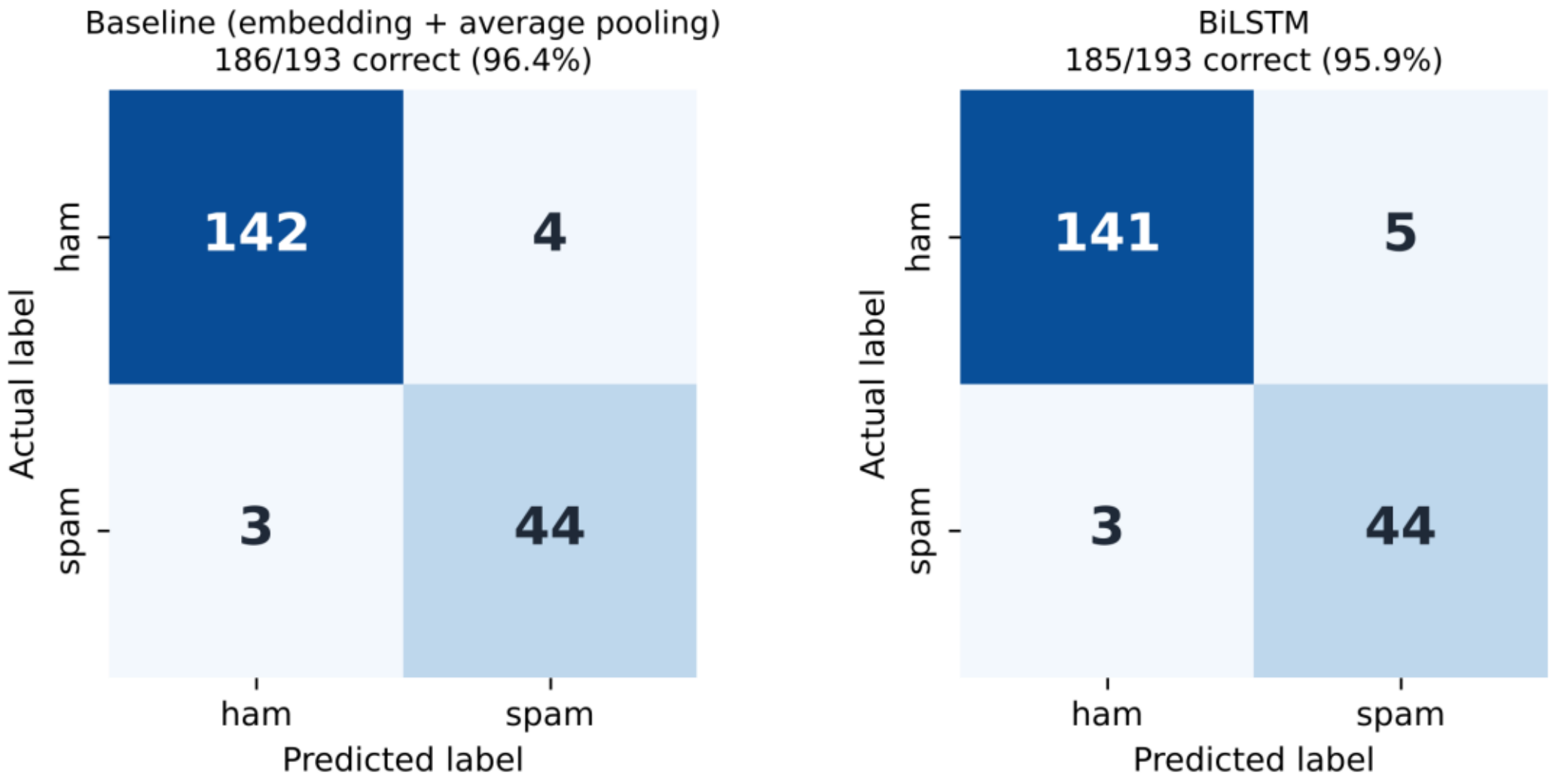

**Figure 3.** Confusion matrices for the baseline (left) and the BiLSTM (right) on the 193-message test set.

In each matrix the rows are the true classes and the columns the predicted ones. The dark diagonal cells hold the correct decisions (142 and 44 for the baseline; 141 and 44 for the BiLSTM), and the pale off-diagonal cells hold the few errors (7 and 8 messages in total). The pattern is identical for the spam row: 44 of 47 spam messages are caught by both models, so the benefit of the class-weighted loss and the validation-tuned threshold shows up as high spam recall.

### 5.3 Summary of the results

In summary, models trained entirely from scratch on a modest, carefully prepared corpus reach about 96% accuracy and macro F1 above 0.94 on held-out, unaugmented messages, with high recall on the minority spam class and a low false-alarm rate. These numbers set a reproducible reference point for native-script Urdu SMS spam detection against which larger corpora, stronger architectures and pretrained models can be compared.

## 6. Discussion

### 6.1 Compact models are effective for short Urdu SMS text

A simple order-invariant model and a sequence-aware BiLSTM obtain almost the same scores. A plausible explanation is that spam in this corpus is characterised by high-salience terms whose presence is highly discriminative regardless of word order, for example words corresponding to "congratulations", "prize", "lakh/crore" amounts, and lottery- or account-related phrases. SMS messages are short (about 12 words on average), which leaves limited room for the long-range dependencies that recurrent models are designed to capture. We offer this as a hypothesis suggested by the results, to be tested with shuffled-word-order inference and n-gram baselines on larger data. The practical message is positive: a lightweight model with a small vocabulary is already effective, which makes it an attractive starting point for efficient or on-device filtering, a use case we plan to quantify in future work.

This finding is specific to short SMS text. For longer documents or sentence pairs, sequence-aware models have more context to exploit, so the choice of architecture for Urdu NLP should reflect text length and task rather than assuming that either family is always superior.

### 6.2 Why leakage-aware evaluation matters

An early version of our pipeline, which augmented before splitting, reported about 99% accuracy, whereas the leakage-aware protocol reports 95.9–96.4%. We present this as an informal observation rather than a controlled experiment, since the two runs used different splits, but it illustrates how augmentation can inflate scores in low-resource settings where synthetic expansion is common [6]. Our near-duplicate audit (Section 3.4) adds a second lesson: in templated text, exact-match checks are necessary but not sufficient. Making these checks explicit, and releasing cluster-grouped splits, is a practical contribution that other low-resource corpora can reuse.

### 6.3 Class imbalance and the precision–recall trade-off

Spam is the minority class in the test set (47 of 193 messages). Class-weighted loss and a validation-tuned threshold are designed to favour spam recall, and both models reach a spam recall of 0.936 with a spam precision of 0.90–0.92. Because a missed spam message is usually more costly than a false alarm, this operating point is appropriate for a filter [4].

## 7. Limitations and Future Work

We state the scope of the results clearly so that they can be used with confidence and extended.

- **Test-set size and single run.** The test set has 193 messages (47 spam), and results come from one split and one seed. Repeated cluster-grouped cross-validation with several seeds, confidence intervals and significance tests (for example McNemar's test) will quantify variance and allow model rankings to be tested statistically.
- **Near-duplicate redundancy.** The 54% near-duplicate overlap in Section 3.4 means that scores under the exact-overlap protocol are best read as an upper reference. Re-evaluating on the cluster-grouped splits is the next experiment and will give a stricter estimate.
- **Baselines.** We deliberately avoided pretrained models to isolate from-scratch performance. Adding TF-IDF with logistic regression, naive Bayes and linear SVM, and fine-tuned multilingual transformers such as mBERT [13] and XLM-R [14], with an equal tuning budget, will show how far a compact from-scratch model can go.
- **Corpus scope.** The corpus is a convenience collection labelled by one primary annotator from a limited circle of contributors, and its ham class consists of personal conversation. A second annotator with inter-annotator agreement (Cohen's kappa), more contributors and sources, and legitimate commercial messages such as bank alerts and delivery notices (hard negatives) will make the benchmark more representative of real filtering.
- **Preprocessing and augmentation.** Digits, URLs and Latin text were removed for simplicity, although they carry spam signal in real traffic; ablations of this choice, of Unicode normalisation, and of each augmentation operation (including the label-conditional vocabulary) are planned. Hybrid pooling-plus-sequence models, character n-gram features and attention over LSTM states are natural architectural extensions.

## 8. Conclusion

We presented a native-script Urdu SMS spam benchmark with a documented corpus, a leakage-aware evaluation protocol with a near-duplicate audit, and two from-scratch neural baselines. Both baselines are strong, reaching 95.9–96.4% accuracy and macro F1 above 0.94 on held-out, unaugmented messages and detecting 44 of 47 spam messages, and they perform comparably, which points to the importance of lexical cues in short Urdu spam. By making the preparation and verification steps explicit, the study offers a reproducible foundation for Urdu-script spam detection and a template for leakage-aware evaluation in other low-resource languages. Extending the benchmark to cluster-grouped cross-validation, stronger and pretrained baselines, and larger independently annotated data is the clear next step.

# References

[1] Almeida, T. A., Hidalgo, J. M. G., & Yamakami, A. (2011). Contributions to the study of SMS spam filtering: New collection and results. In Proceedings of the 11th ACM Symposium on Document Engineering (pp. 259–262). ACM.

[2] Ayaz, M., Nizamani, S., Chandio, A. A., & Luhana, K. K. (2024). Detection of Roman Urdu fraud/spam SMS in Pakistan using machine learning. International Journal of Computing and Digital Systems, 15(1), 1053–1061. https://doi.org/10.12785/ijcds/150174

[3] Bilal, M., Khan, A., Jan, S., Musa, S., & Ali, S. (2023). Roman Urdu hate speech detection using transformer-based model for cyber security applications. Sensors, 23(8), 3909. https://doi.org/10.3390/s23083909

[4] He, H., & Garcia, E. A. (2009). Learning from imbalanced data. IEEE Transactions on Knowledge and Data Engineering, 21(9), 1263–1284. https://doi.org/10.1109/TKDE.2008.239

[5] Hochreiter, S., & Schmidhuber, J. (1997). Long short-term memory. Neural Computation, 9(8), 1735–1780. https://doi.org/10.1162/neco.1997.9.8.1735

[6] Kapoor, S., & Narayanan, A. (2023). Leakage and the reproducibility crisis in machine-learning-based science. Patterns, 4(9), 100804. https://doi.org/10.1016/j.patter.2023.100804

[7] Karimi, A., Rossi, L., & Prati, A. (2021). AEDA: An easier data augmentation technique for text classification. In Findings of the Association for Computational Linguistics: EMNLP 2021 (pp. 2748–2754). ACL.

[8] Mehmood, K., Afzal, H., Majeed, A., & Latif, H. (2015). Contributions to the study of bi-lingual Roman Urdu SMS spam filtering. In 2015 National Software Engineering Conference (NSEC) (pp. 42–47). IEEE.

[9] Mikolov, T., Chen, K., Corrado, G., & Dean, J. (2013). Efficient estimation of word representations in vector space. arXiv preprint arXiv:1301.3781.

[10] Roy, P. K., Singh, J. P., & Banerjee, S. (2020). Deep learning to filter SMS spam. Future Generation Computer Systems, 102, 524–533. https://doi.org/10.1016/j.future.2019.09.001

[11] Siddique, Z. B., Khan, M. A., Din, I. U., Almogren, A., Mohiuddin, I., & Nazir, S. (2021). Machine learning-based detection of spam emails. Scientific Programming, 2021, Article 6508784. https://doi.org/10.1155/2021/6508784

[12] Wei, J., & Zou, K. (2019). EDA: Easy data augmentation techniques for boosting performance on text classification tasks. In Proceedings of EMNLP-IJCNLP 2019 (pp. 6382–6389). ACL.

[13] Devlin, J., Chang, M.-W., Lee, K., & Toutanova, K. (2019). BERT: Pre-training of deep bidirectional transformers for language understanding. In Proceedings of NAACL-HLT 2019 (pp. 4171–4186). ACL.

[14] Conneau, A., Khandelwal, K., Goyal, N., et al. (2020). Unsupervised cross-lingual representation learning at scale. In Proceedings of ACL 2020 (pp. 8440–8451). ACL.